\documentclass{article}
\usepackage{spconf,amsmath,graphicx,hyperref}
\usepackage{amssymb}
\usepackage{cite}
\usepackage{algorithm}
\usepackage{algpseudocode}
\hypersetup{hidelinks}

\usepackage{graphicx}
\usepackage{subcaption}

\newcommand{\Nset}{\mathcal{N}}
\newcommand{\Cset}{\mathcal{C}}

\title{Joint KV Cache Scheduling and Resource Allocation \\for Collaborative LLM Inference in Wireless Edge Networks}

\name{%
    \begin{tabular}{@{}c@{}}
        \itshape
        Zeshen Li$^{\dagger}$ \quad
        Fangming Zhao$^{\dagger}$ \quad
        Zihan Chen$^{\ddagger}$\thanks{\textit{Corresponding authors: Zihan Chen and Howard H. Yang.}} \quad
        Yanli Yuan$^{\S}$ \\[0.5ex]
        Chao Xu$^{\ast}$  \quad  
        Jihong Park$^{\ddagger}$ \quad        
        Tony Q.S. Quek$^{\ddagger}$ \quad
        Howard H. Yang$^{\dagger}$
    \end{tabular}%
}

\address{%
    $^{\dagger}$ ZJU-UIUC Institute, Zhejiang University,
    Haining 314400, China \\[0.5ex]
    $^{\ddagger}$ ISTD Pillar, Singapore University of Technology and Design,
    Singapore 487372 \\[0.5ex]
    $^{\S}$ Beijing Institute of Technology, Beijing 100081, China \\[0.5ex]
    $^{\ast}$ School of Information Engineering, Northwest A\&F University, Yangling 712100, China
}

\begin{document}
\maketitle
\begin{abstract}
Key-value (KV) cache sharing enables on-device large language models (LLMs) to improve inference accuracy by reusing latent representations from a more capable LLM at a base station. 
However, serving diverse request from multiple clients incurs heterogeneous communication and computation costs with different accuracy gains, while purely efficiency-oriented scheduling may repeatedly overlook disadvantaged clients. 
This paper investigates multi-client KV-cache-based collaborative inference over wireless edge networks. We formulate a QoS-aware optimization problem that jointly determines collaboration decisions, transmission powers, bandwidths, and computing rates, balancing accuracy improvement, service-age coverage, latency, and energy consumption. 
We then develop a QoS-aware greedy alternating optimization (QGAO) algorithm that greedily admits clients according to their estimated net utilities and alternately optimizes the continuous resources. 
Experimental results show that QGAO enables efficient and QoS-aware KV-cache-based collaborative inference, consistently outperforming low-complexity baselines and matching exhaustive enumeration with substantially lower computational cost.
\end{abstract} \vspace{-0.2cm}



\section{Introduction}\vspace{-0.3cm}
\label{sec:introduction}
Deploying large language models (LLMs) on end devices enables intelligent services directly at the network edge. However, on-device LLMs are often constrained by limited computational and memory resources. To address this, a more capable LLM at a base station (BS) can assist on-device LLMs through collaborative inference~\cite{cheng2025large}. Compared with token-based collaboration, which requires re-prefilling the received tokens, having the BS LLM shares its key-value (KV) cache conveys richer contextual information and avoids redundant on-device computation~\cite{liu2026droidspeak,fu2026cache}.
Nevertheless, the effectiveness of such BS-assisted inference depends critically on how the KV Cache is generated, transmitted, and scheduled under constrained wireless communication and computing resources.



Existing works have investigated these aspects of KV Cache sharing through cache management and compression~\cite{kwon2023pagedattention,gim2024promptcache,zheng2024sglang,liu2024cachegen}, edge cache transfer and heterogeneous-model collaboration~\cite{lee2026low,chen2026federated}, and distributed serving and resource scheduling~\cite{zhong2024distserve,patel2024splitwise,sun2024llumnix,stojkovic2025dynamollm,sheng2024fairness}, respectively.  
Although enabling efficient KV cahe sharing-based collaborative inference, these works overlook the trade-off between service performance and resource consumption in constrained edge networks, where a more capable BS-hosted LLM transmits KV Caches to multiple clients running smaller LLMs for different tasks.

To address these challenges, recent studies have explored power control~\cite{lipengtoken} and accuracy-aware cache transfer~\cite{kim2026impactho}. 
However, these works fail to consider that client requests differ in length, concurrently with different communication and computation costs of their KV Caches, and the performance gain from KV Cache assistance. Ignoring this can lead to inefficient resource usage and leave some clients unserved for long periods, degrading the quality of service (QoS) in terms of both efficiency and fairness.
This raises a natural question: \textit{which client requests should the BS serve with its KV caches, and how should communication and computation resources be jointly allocated to maximize QoS?}

In this paper, we answer this question by jointly considering the accuracy gain of KV Cache assistance, its latency, resource consumption, and fairness among clients within a unified QoS-aware framework.
Buidling upon this, we first formulate a joint KV Cache scheduling and resource allocation problem that couples collaboration decisions with communication and computation resource allocation. Second, we develop a QoS-aware greedy alternating optimization (QGAO) algorithm that combines priority-based admission with resource-allocation updates through convex subproblems, avoiding exhaustive enumeration over client subsets. 
Experimental results show that QGAO achieves higher joint utility than several low-complexity baselines and matches the joint utility of exhaustive enumeration while
substantially reducing computational cost.

\section{System Model and Formulation} \vspace{-0.2cm}
\label{sec:model}
\subsection{KV-Based Collaborative LLM Inference}
\begin{figure}
    \centering
    \includegraphics[width=\linewidth]{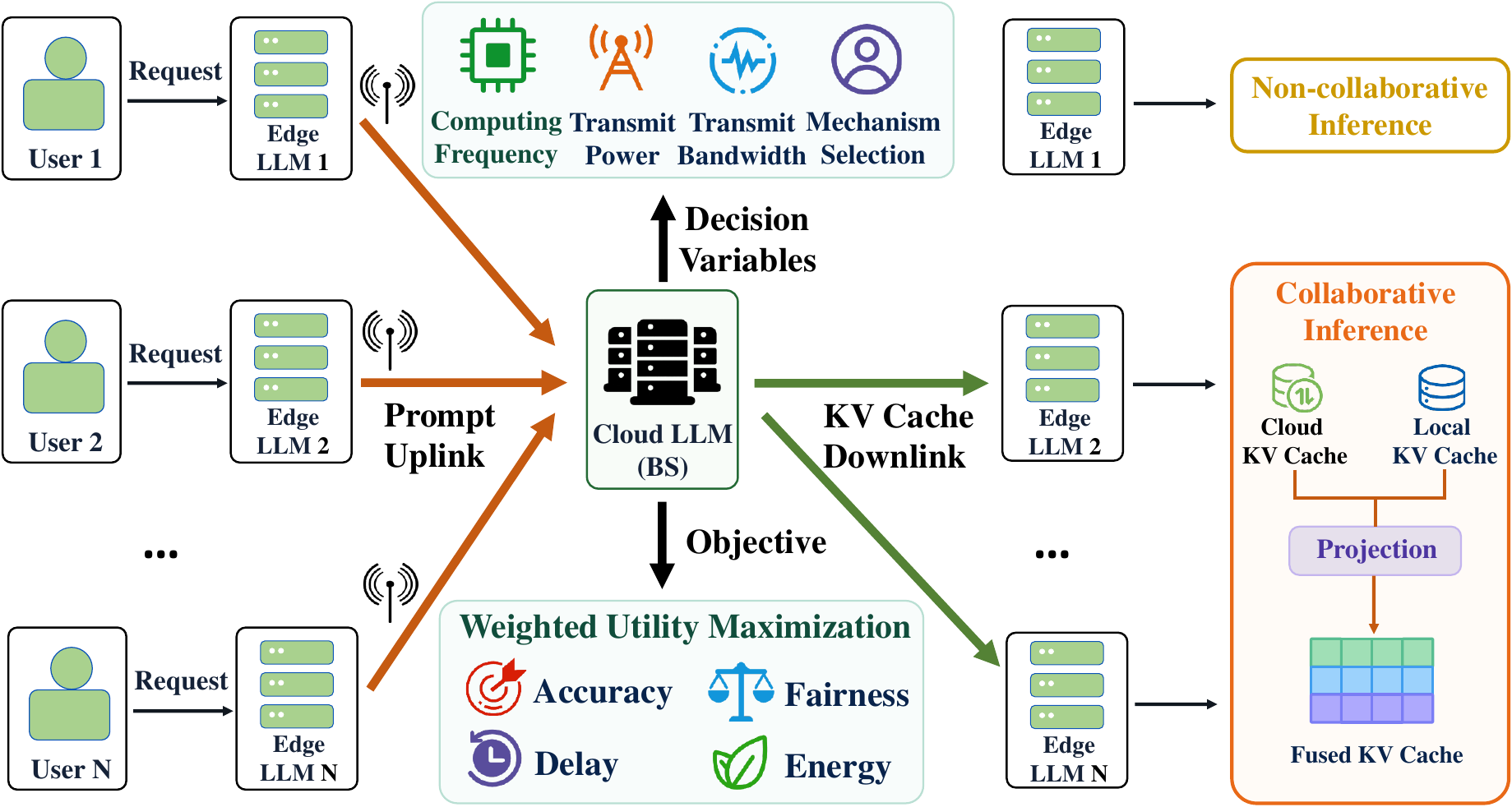}
    \caption{QoS-aware collaborative LLM inference over edge networks, where the BS selects devices for KV Cache sharing and allocates resources to balance accuracy, fairness, latency, and energy.}
    \label{fig:KVBasedLLM} \vspace{-0.5cm}
\end{figure}

Consider an edge network comprising one BS equipped with an LLM and $N$ clients, indexed by $\Nset=\{1, \ldots, N\}$, each running a smaller language model. The clients interact with the BS over multiple rounds to improve their local inference performance. 
Within each round, every client uploads its input sequence to the BS and generates local KV Cache. 
Let $S_n$ denote the number of input tokens of client $n$. 
Input-upload latency is assumed negligible relative to KV Cache generation and downlink delivery.
Before generating any KV Cache, the BS selects a collaboration set $\Cset\subseteq\Nset$, with $x_n=1$ if $n\in\Cset$ and $x_n=0$ otherwise.
As shown in Fig. \ref{fig:KVBasedLLM}, for each selected client, the BS performs prefill pass on its inputs to generate and transmit the corresponding KV Cache with optimized resources. A pretrained fusion module maps the received cache into the client's representation space and combines it with the local cache for subsequent decoding \cite{fu2026cache}. Unselected clients perform local-only inference.

\subsection{Collaboration Costs and Service Age}
Although local-only and collaborative inference may incur different client-side costs due to their different output
sequences and the additional KV reception and fusion, we neglect these differences for analytical simplicity.
Accordingly, we consider only the additional BS-side latency
and energy incurred by collaborative inference.
We specify the costs associated with computation and communication at the BS by sharing the KV Cache. 
Following~\cite{lipengtoken}, the KV-generation workload and downlink payload for client $n$ are modeled as
\begin{equation}
W_n=2k_1S_n^2+k_2S_n+k_3,
\quad
D_n=32LHd_hS_n,
\label{eq:workload_payload}
\end{equation}
where $W_n$ is measured in floating-point operations
(FLOPs), and $D_n$ is measured in bits. 
The architecture-dependent coefficients $k_1$, $k_2$, and $k_3$ are given by
$k_1 = 2LHd_h$,
$ k_2 = 8LHd_hd_m+4Ld_md_f,$
$k_3= 2d_md_v$,
where $L$, $H$, $d_h$, $d_m$, $d_f$, and $d_v$ denote
the number of layers, number of attention heads,
head dimension, hidden dimension, feed-forward dimension,
and vocabulary size, respectively.

For each selected client, the BS allocates transmission
power $p_n$, orthogonal downlink bandwidth $B_n$, and
effective computing rate $f_n$ (measured in FLOPs/s).
Assuming that the channel remains constant in every communication round, the downlink transmission rate is
\begin{equation}
R_n(p_n,B_n)
=
B_n\log_2\left(1+\frac{p_nh_n}{B_nN_0}\right),
\label{eq:rate}
\end{equation}
where $h_n>0$ is the channel power gain and $N_0$ is
the noise power spectral density. With KV transmission following generation, the additional
BS-side service latency for client $n$ is
\begin{equation}
T_n
=
W_n/f_n
+
{D_n}/{R_n(p_n,B_n)}.
\label{eq:latency}
\end{equation}


Furthermore, the dynamic computing power
allocated to client $n$ can be modeled as $\kappa_n f_n^3$\cite{mao2016dynamic},
where $\kappa_n>0$ is a hardware-dependent coefficient.
As the generation
time of KV Cache is $W_n/f_n$, the resulting BS energy consumption,
including computation and transmission, can be calculated as:
\begin{equation}
E_n=\kappa_n W_n f_n^2+p_nD_n/[R_n(p_n,B_n)].
\label{eq:energy}
\end{equation}
When resources are limited, optimizing only the service benefits and costs could lead to overly concentrated resource allocation toward only a few clients, leaving others without assistance from the BS for long periods. Therefore, we further introduce a notion termed \textit{service age} to account for service fairness in our mechanism design.
Specifically, let $q_n\in\mathbb{Z}_{\geq 0}$ denote the number of consecutive
rounds in which client $n$ has not received BS assistance (measured at the beginning of the current round).
The service age is reset to zero upon successful collaborative
service and increases by one otherwise. 
Note that, for a given communication round, the service ages $\{q_n\}$ are constants available to the BS.
We use $q_n+1$ as the age-based service weight,
assigning higher priority to clients that have waited
longer for assistance. 

\subsection{Joint Optimization Problem}
The BS-provided KV Cache can enhance the clients' inference accuracy. However, serving more clients incurs additional computation and transmission costs at the BS. Under limited resources, BS-assisted LLM inference thus involves inherent trade-offs among accuracy, energy consumption, latency, and service fairness, motivating a multi-objective optimization problem.

More precisely, we jointly optimize the collaboration set $\Cset$ as well as the
resource-allocation vectors associated with transmit power, bandwidth, and computing rate, denoted by
$\boldsymbol p=(p_1,\ldots,p_N)$,
$\boldsymbol B=(B_1,\ldots,B_N)$, and
$\boldsymbol f\!=\!(f_1,\ldots,f_N)$, respectively, to balance accuracy gain,
age-weighted service, latency, and energy consumption.
Regarding the inference accuracy, let $A_n^{\mathrm{loc}}$ and $A_n^{\mathrm{col}}$ denote the
empirically measured accuracies of local and collaborative
inference, respectively. Their values can be estimated
in advance through statistical evaluation on representative
samples of each client's workload~\cite{CalibrationModels,
keller2026expanding}. Define
$\Delta A_n=A_n^{\mathrm{col}}-A_n^{\mathrm{loc}}>0$ as the
accuracy gain of client $n$. Then, serving a
collaboration set $\Cset$ provides total accuracy
gain of $\sum_{n\in\Cset}\Delta A_n$.

To place these metrics on comparable scales, we normalize
each one of them using fixed reference values. Assuming $\Delta A_n>0$
for all $n\in\Nset$, we define the accuracy and service-age reference
values $A_{\mathrm{ref}}
=
\sum_{n\in\Nset}\Delta A_n$
and 
$Q_{\mathrm{ref}}=\sum_{n\in\Nset}(q_n+1),$ respectively,
which represent the total potential accuracy gain and
service-age weight. For the latency and energy, we use a reference allocation
in which all $N$ clients receive collaborative service
with equally shared resources, i.e.,
$\widehat p_n=P_{\max}/N$,
$\widehat B_n=B_{\max}/N$, and
$\widehat f_n=F_{\max}/N$.
Here, $P_{\max}$, $B_{\max}$, and $F_{\max}$ are
the BS's total transmission power, bandwidth, and
computing rate budgets, respectively.
Substituting this allocation into
\eqref{eq:latency} and \eqref{eq:energy} gives
the reference values
$T_{\mathrm{ref}}=\sum_{n\in\Nset}\widehat T_n$
and
$E_{\mathrm{ref}}=\sum_{n\in\Nset}\widehat E_n$.
All normalization constants are computed before
optimization and remain fixed regardless of
the selected collaboration set.

Let $U$ denote the system utility containing the
normalized accuracy gain, age-weighted service, latency,
and energy consumption. The resulting optimization problem
is
\begin{subequations}
\label{eq:main_problem}
\begin{align}
&\max_{\Cset,\boldsymbol p,\boldsymbol B,\boldsymbol f}
 \,
 U={}
\lambda_A
\frac{\sum_{n\in\Cset}\Delta A_n}{A_{\mathrm{ref}}}
+
\lambda_Q
\frac{\sum_{n\in\Cset}(q_n+1)}{Q_{\mathrm{ref}}}
\nonumber\\
&\qquad\quad\qquad-\lambda_T
\frac{\sum_{n\in\Cset}T_n}{T_{\mathrm{ref}}}
-
\lambda_E
\frac{\sum_{n\in\Cset}E_n}{E_{\mathrm{ref}}},
\label{eq:main_objective}\\
&~~\mathrm{s.t.}\quad
\|\boldsymbol p\|_1\leq P_{\max},\;
\|\boldsymbol B\|_1\leq B_{\max},\;
\|\boldsymbol f\|_1\leq F_{\max},
\label{eq:resource_constraints}\\
&  \qquad\quad
p_n,B_n,f_n>0,\; n\in\Cset,\;
\Cset\subseteq\Nset,
\label{eq:selection_constraint}
\end{align}
\end{subequations}
where $||\cdot||_1$ is the $L_1$-norm.
The positive weights $\lambda_A$, $\lambda_Q$, $\lambda_T$,
and $\lambda_E$ specify the relative importance of the four
metrics.
The first two terms capture normalized accuracy and
age-weighted service, while the others penalize latency
and energy.
The problem couples client selection with nonlinear
resource allocation, motivating the low-complexity
algorithm developed next.

\section{The QGAO Algorithm} \vspace{-0.2cm}
\label{sec:algorithm}

In this section, we detail the design of our QGAO algorithm. First, we define the normalized collaboration benefit of client $n$ and the latency and energy cost coefficients as
\begin{equation}
\begin{aligned}
v_n
&=
\lambda_A\frac{\Delta A_n}{A_{\mathrm{ref}}}
\!+\!
\lambda_Q\frac{q_n+1}{Q_{\mathrm{ref}}},
\quad
a=\frac{\lambda_T}{T_{\mathrm{ref}}},
\quad
b=\frac{\lambda_E}{E_{\mathrm{ref}}}.
\end{aligned}
\label{eq:algorithm_coefficients}
\end{equation}
Here, $v_n$ captures the accuracy improvement and
service-age reward obtained by serving client $n$.
The joint utility can then be written as
$U=\sum_{n\in\Cset}(v_n-aT_n-bE_n)$.

\subsection{QoS-Aware Client Selection}

Under a fixed equal-share allocation
$(\widehat p_n,\widehat B_n,\widehat f_n)$, let
$\widehat T_n$ and $\widehat E_n$ denote the estimated
service latency and energy consumption of client $n$,
respectively. We define the client-selection score
$\pi_n=v_n-a\widehat T_n-b\widehat E_n$, which balances
the accuracy and service age benefit $v_n$ against the
estimated resource costs.
A larger $\pi_n$ indicates that serving client $n$ will contribute more to the system utility. 

Starting from $\Cset=\varnothing$, clients are examined in descending
order of $\pi_n$. For each examined client, we temporarily
add it to the current collaboration set and reoptimize the
resource allocation for the resulting candidate set. The
client is retained only if the new allocation improves the
joint utility; otherwise, it is removed, and the algorithm
continues with the remaining clients.

\subsection{Resource Allocation}
For a fixed nonempty $\Cset$, let $J$ denote the weighted
latency and energy cost. Resource allocation minimizes
\begin{equation}
J=\sum_{n\in\Cset}\left(
\frac{aW_n}{f_n}
+b\kappa_nW_nf_n^2
+\frac{(a+bp_n)D_n}{R_n(p_n,B_n)}
\right),
\label{eq:resource_cost}
\end{equation}
subject to~\eqref{eq:resource_constraints} and~\eqref{eq:selection_constraint}.

\textbf{Computing-rate update:}
The computing subproblem is convex. Let $\mu\geq0$ denote
the Lagrange multiplier associated with the computing-rate
budget. The optimal rate of each selected client satisfies
\begin{equation}
-aW_n/f_n^2
+2b\kappa_nW_nf_n+\mu=0.
\label{eq:compute_kkt}
\end{equation}
For a given $\mu$, this equation has a unique positive root
$f_n(\mu)$ that decreases monotonically with $\mu$. By the
KKT condition~\cite{boyd}, we set
$\mu=0$ if the resulting rates meet the budget; otherwise,
the budget constraint is active, and the unique $\mu$ satisfying
$\sum_{n\in\Cset}f_n(\mu)=F_{\max}$ can be found by bisection.

\textbf{Communication-resource update:}
Powers and bandwidths are optimized alternately.
For fixed bandwidths, introduce transmission durations
$\tau_n=D_n/R_n(p_n,B_n)$, yielding
\begin{equation}
p_n(\tau_n;B_n)=B_nN_0
\left(2^{D_n/(B_n\tau_n)}-1\right)/h_n.
\label{eq:power_time}
\end{equation}
The power update minimizes
$\sum_{n\in\Cset}[a\tau_n+b\tau_np_n(\tau_n;B_n)]$
over positive durations under the total power budget.
For fixed powers, the bandwidth update minimizes
$\sum_{n\in\Cset}(a+bp_n)D_n/R_n(p_n,B_n)$
over positive bandwidths under the total bandwidth budget.
Both subproblems are convex: the transmission power and energy are convex in duration for fixed bandwidth,
while the reciprocal rate is convex in bandwidth
for fixed power~\cite{boyd}.

As shown in Algorithm~\ref{alg:QGAO}, whenever client $n$
is tentatively added to the collaboration set
$\Cset$, resources are reoptimized for the enlarged set
$\Cset'=\Cset\cup\{n\}$. 
The computing rates are optimized once, while the transmit powers
and bandwidths are initialized by equal sharing and
alternately updated until reaching the stopping criteria.
Each exact update preserves feasibility and does not increase
the cost $J$, ensuring convergence of the inner
objective values. The outer procedure examines at most $N$
clients and retains only utility-improving admissions (without guaranteeing global optimality). The overall
complexity is
$\mathcal{O}(N\log N+NI_{\max}C_{\mathrm{cvx}}(N))$,
where $I_{\max}$ denotes the maximum number of alternating
iterations and $C_{\mathrm{cvx}}(N)$ bounds the cost of one
resource-block solve involving at most $N$ clients.


\begin{algorithm}[t]
\caption{QGAO for Collaborative LLM Inference}
\label{alg:QGAO}
\begin{algorithmic}[1]
\Require Client parameters, budgets, and weights
\Ensure $\Cset$, $\boldsymbol p$, $\boldsymbol B$,
and $\boldsymbol f$
\State Compute $\pi_n$ and sort clients in descending order
\State $\Cset\gets\varnothing$, $U\gets0$ \qquad \textit{// Initialization}
\State $\boldsymbol p,\boldsymbol B,\boldsymbol f
\gets\boldsymbol 0$
\For{each client $n$ in the sorted order}
    \State $\Cset'\gets\Cset\cup\{n\}$\qquad \textit{// Tentative admission}
    \State Optimize computing rates $\boldsymbol f'$
    for $\Cset'$
    \State Alternately optimize $\boldsymbol p'$
    and $\boldsymbol B'$ until stopping
    \State Evaluate the resulting utility $U'$
    \If{$U'>U$}
        \State $\Cset\gets\Cset'$, $U\gets U'$
        \State $(\boldsymbol p,\boldsymbol B,\boldsymbol f)
        \gets(\boldsymbol p',\boldsymbol B',\boldsymbol f')$
    \EndIf
\EndFor
\State \Return $\Cset$, $\boldsymbol p$,
$\boldsymbol B$, $\boldsymbol f$
\end{algorithmic}
\end{algorithm}

\begin{figure}[t!]
\centering
\begin{subfigure}[t]{0.50\columnwidth}
    \centering
    \includegraphics[width=\linewidth]{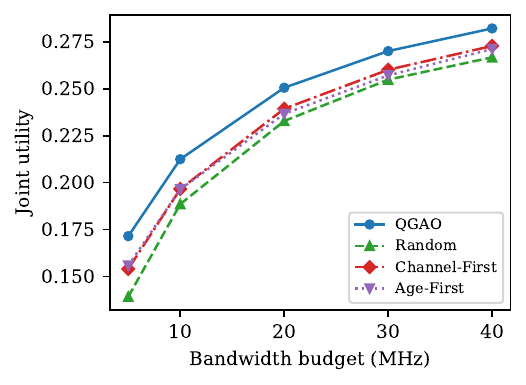}
    \caption{Varying bandwidth budget.}
    \label{fig:f1a}
\end{subfigure}%
\hspace{-0.01\columnwidth}%
\begin{subfigure}[t]{0.50\columnwidth}
    \centering
    \includegraphics[width=\linewidth]{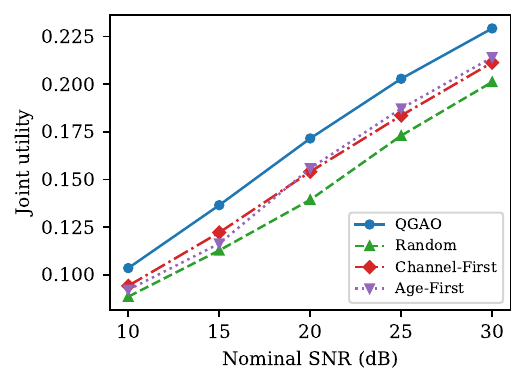}
    \caption{Varying nominal SNR.}
    \label{fig:f1b}
\end{subfigure}
\caption{Joint utility under different wireless conditions.}
\label{fig:f1}
\vspace{-0.6cm}
\end{figure}
\begin{table}[t]
\caption{Runtime and speedup with Qwen2.5-1.5B at the BS.}
\label{tab:speedup}
\centering
\footnotesize
\setlength{\tabcolsep}{5pt}
\begin{tabular}{c|ccc}
\hline
$N$ & QGAO (s) & Enumeration (s) & Speedup \\
\hline
4  & 0.027 & 0.096  & $3.6\times$   \\
6  & 0.052 & 0.573  & $11.0\times$  \\
8  & 0.087 & 2.970  & $34.3\times$  \\
10 & 0.133 & 15.066 & $113.0\times$ \\
\hline
\end{tabular}
\vspace{-1.2em}
\end{table}

\section{Simulation Results} \vspace{-0.2cm}
\label{sec:simulation}

We consider the BS is equipped with Qwen2.5-1.5B and
$N=20$, each client deploys a Qwen3-0.6B. The BS model
parameters follow its actual architecture. The input length
is uniformly sampled from $[64,512]$ tokens, while the
service age is uniformly sampled from $[0,20]$. The channel
power gain (in dB) follows $\mathcal{N}(-110,10^2)$, and the
noise power spectral density is
$N_0=2\times10^{-20}$~W/Hz. Unless otherwise specified,
the power and computing budgets are $P_{\max}=1$~W and
$F_{\max}=10^{12}$~FLOPs/s, respectively. All experiments
are conducted on OpenBookQA with
$(\lambda_A,\lambda_Q,\lambda_T,\lambda_E)
=(0.25,0.25,0.25,0.25)$.

We compare QGAO with three low-complexity baselines:
Random selects clients randomly, whereas Channel-First
and Age-First prioritize stronger channels and larger
service ages, respectively. The baselines equally allocate
resources among selected clients while optimizing total
power and computing-resource utilization. Results are
averaged over 20 independent realizations.

Fig.~\ref{fig:f1a} presents the joint utility under different
downlink bandwidth budgets. The figure shows that the utility of all methods increases with the available bandwidth because a larger
bandwidth reduces the latency and energy required for
KV Cache delivery. QGAO consistently outperforms the
baselines across the entire range, improving the joint
utility by up to $10.07\%$ over the best-performing
baseline, validating the benefit of joint client selection and resource allocation. 

Fig.~\ref{fig:f1b} evaluates the impact of channel quality
with the bandwidth fixed at $5$~MHz. Under equal power and
bandwidth sharing, the nominal SNR is calculated as
$\gamma_{\mathrm{nom}}=P_{\max}\bar h/(B_{\max}N_0)$,
where $\bar h$ is the average channel power gain. The joint utility
increases as the channel improves because the KV Cache
transmission cost decreases. QGAO achieves the highest
utility at all tested SNR values, outperforming the
best-performing baseline by $7.11\%$--$11.76\%$.

Table~\ref{tab:speedup} compares QGAO with exhaustive client-set enumeration under the same inner resource-allocation procedure.
In all evaluated cases, QGAO achieves exactly the same joint
utility as exhaustive enumeration. However, while the
runtime of QGAO grows slowly with $N$, enumeration becomes
increasingly expensive because it examines $2^N-1$ nonempty
client subsets. At $N=10$, QGAO is approximately $113$
times faster than enumeration, demonstrating its favorable
performance--complexity tradeoff.

\section{Conclusion} \vspace{-0.2cm}
\label{sec:conclusion}

This paper investigated multi-client QoS-aware KV-cache-based collaborative inference, formulated as a joint KV-cache scheduling and resource allocation problem. The formulation balances empirical accuracy gains, and service-age coverage against latency and energy costs. The proposed QGAO algorithm combines priority-based greedy admission with convex sub-problems, matching the utility of exhaustive enumeration at far lower cost. Extending this work to dynamic scheduling with long-term service guarantees remains future work.

\bibliographystyle{IEEEbib}
\bibliography{refs}

\end{document}